\documentclass{article}
\usepackage{Style/arxiv}
\usepackage[numbers,sort&compress]{natbib}
\usepackage[utf8]{inputenc}
\usepackage[T1]{fontenc}
\usepackage{hyperref}
\usepackage{url}
\usepackage{booktabs}
\usepackage{array}
\usepackage{amsfonts}
\usepackage{nicefrac}
\usepackage{microtype}
\usepackage{graphicx}
\usepackage{doi}
\usepackage[section]{placeins}  
\AtBeginDocument{%
  }

\usepackage{algpseudocode}
\usepackage{algorithm}
\usepackage{tikz-cd}
\usepackage{amsmath}
\usepackage{amsthm}
\usepackage{booktabs}
\usepackage{multirow}
\usepackage{amsmath,amssymb,amsthm}
\usepackage{graphicx}
\usepackage{subcaption}
\usepackage{bm}

\usepackage{xr}
\usepackage{float}
\usepackage{wrapfig}
    \usepackage{caption}
    \usepackage{subcaption}
\usepackage{listings}

\usepackage{thmtools}
\usepackage{thm-restate}

\newcommand{\SO}{\mathrm{SO}(3)}
\newcommand{\R}{\mathbb{R}}

\title{Lost in Rotation:\\Video World Models Cannot Track SO(3) State}

\author{
Rajit Rajpal \\
    School of Mathematics \\
    University of Edinburgh \\
    \texttt{rajpal106@berkeley.edu}
    \And
Cameron Barker \\
    School of Informatics \\
    University of Edinburgh
    \And
Benedict Leimkuhler \\
    School of Mathematics \\
    University of Edinburgh
    \And
Elliot Crowley \\
    School of Engineering \\
    University of Edinburgh
    \And
Henry Gouk \\
    School of Informatics \\
    University of Edinburgh
}

\renewcommand{\shorttitle}{Lost in Rotation: Video World Models Cannot Track SO(3) State}

\hypersetup{
pdftitle={Lost in Rotation: Video World Models Cannot Track SO(3) State},
pdfauthor={Rajit Rajpal, Cameron Barker, Benedict Leimkuhler, Elliot Crowley, Henry Gouk},
}

\begin{document}
\maketitle
\begin{abstract}
Video world models have recently gained wide attention as interactive simulators of the physical world. To serve as simulators, they must be capable of modelling the underlying physical state dynamics. We study whether their attention mechanisms can track rotations in $\SO$, a state relevant to camera motion and robot orientation. Sliding-window softmax attention discards earlier frames, while linear attention updates a fixed-size memory. We show that linear attention composes rotations exactly only when its transitions are both non-commuting and norm-preserving. Diagonal transitions commute, and delta-rule transitions shrink the state unless their gates saturate. We introduce a sphere benchmark with known rotations and also test real $360^\circ$ panoramas with camera motion. On the sphere, linear-attention models and sliding-window softmax attention track rotations within their training horizon but drift beyond it, full-window softmax attention fails abruptly, and models given the composed rotation remain accurate. In panoramas, models follow individual rotations yet lose their absolute pose and fail to reproduce earlier views when the camera returns to them. These results highlight the need for memory transitions that preserve rotation composition.
\end{abstract}

\section{Introduction}\label{sec:intro}

\begin{figure}[t]
\centering
\includegraphics[width=0.85\textwidth]{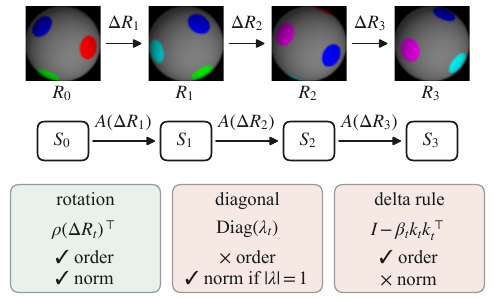}
\caption{Tracking a rotation with linear attention. A sphere is rotated by increments, $R_t=R_{t-1}\,\Delta R_t$ (top). A linear-attention memory updates its state as $S_t=A_t\,S_{t-1}+B_t$, with a transition $A_t$ computed from the action (middle). To compose the rotations, $A_t$ must keep their order and the norm of the state (bottom). A rotation of the state, $\rho(\Delta R_t)^{\top}$ for a representation $\rho$ of $\SO$, does both. Diagonal transitions, as in GLA, Mamba and RoPE, commute and lose the order. Delta-rule transitions, as in DeltaNet and KDA, keep the order but shrink the state unless their gates saturate.}
\label{fig:concept}
\end{figure}

Video world models such as Genie~\cite{bruce2024genie}, UniSim~\cite{yang2024unisim}, Matrix-Game~\cite{he2025matrixgame2} and Waypoint-1.5~\cite{rajpal2026waypoint15realtimevideoworld} are increasingly used as interactive simulators of the physical world. Their applications include camera-controlled video generation~\cite{he2024cameractrl,li2025cameras}, navigation~\cite{bar2025nwm} and robotic manipulation~\cite{yang2024unisim}, where the generated frames must stay consistent with the actions taken. A model that moves a camera must keep track of its orientation as it rotates, and a model that simulates a robot must keep track of the orientation of the robot's end-effector as it moves. Generating plausible individual frames is not enough. The model must maintain the state of the world and preserve physical consistency with every action over long horizons where errors can accumulate.

Softmax attention~\cite{vaswani2017attention} lets each frame attend to all earlier frames. Its cost therefore grows with the length of the video, which motivates a sliding window that ejects old frames~\cite{po2025longcontext,shin2026statefulvwm}. Linear attention~\cite{katharopoulos2020transformers} instead keeps a memory of fixed size and updates it at every step with an input-dependent transition $A_t$ and write $B_t$,
\begin{equation}\label{eq:linattn}
S_t=A_t\,S_{t-1}+B_t,\qquad o_t=S_t^{\top}q_t .
\end{equation}
GLA~\cite{yang2024gla} and Mamba~\cite{gu2024mamba,dao2024transformers} use diagonal transitions, and DeltaNet uses the delta rule~\cite{schlag2021linear,yang2024parallelizing}. Two steps of~\eqref{eq:linattn} compose into one step of the same form, which lets these models train in parallel with associative scans or chunkwise matrix multiplications on GPU tensor cores. Linear attention and Gated DeltaNet~\cite{yang2025gated} already appear in video models~\cite{chen2025sanavideo,wang2025lingen,zhu2026sanawm}. The transition is the only part of~\eqref{eq:linattn} that acts on what the memory already holds. Whether these memories can maintain a state over long videos therefore depends on it.

We study this question through rotations. The orientation of a camera, an object or an end-effector evolves by composing successive rotations,
\begin{equation}\label{eq:task}
R_t=R_{t-1}\,\Delta R_t,\qquad R_N=R_0\,\Delta R_1\cdots\Delta R_N ,
\end{equation}
in the group $\SO$, where rotations about different axes do not commute. A memory that tracks orientation must keep the order of the rotations, and it must neither shrink nor distort what it stores over many steps. Rotation tracking therefore tests whether a memory composes its state over time, rather than whether it recognizes individual frames or actions.

State tracking is also a known theoretical limit of sequence models. Under standard complexity assumptions, transformers of constant depth and linear attention with diagonal transitions cannot track non-solvable permutation groups such as $A_5$ at every length~\cite{barrington1989bounded,liu2023transformers,merrill2024illusion}, and richer transitions lift this limit~\cite{grazzi2025unlocking,siems2025deltaproduct,siems2026complexkdaunderstandingenhancing, shaj2026kalman}. $\SO$ contains $A_5$ as the rotations of the icosahedron, so rotations are at least as hard to track.

Video world models make this testable. \citet{shin2026statefulvwm} rendered a shell game in which five cups are swapped over a hidden ball, a visual form of tracking in $S_5$, and asked whether video diffusion models recover the position of the ball. We introduce a sphere benchmark that does the same for rotations: a video diffusion model renders a sphere frame by frame under known rotations (Section~\ref{sec:sphere}).
We also test a rotating camera inside real $360^\circ$ panoramas, where the camera returns to views from earlier in the video and the model must redraw them (Section~\ref{sec:pano}).
In both tasks the model is given the rotation of every step. Interactive world models are likewise conditioned on per-step increments, such as pose or robot end-effector deltas, and hence must learn and compose their effects themselves.
Camera-controlled generators avoid this composition because they are given the pose of every frame. Some world models integrate their actions into poses outside the network~\cite{nam2026worldcam,hong2025relic}.

We show that linear attention with diagonal or delta-rule transitions cannot compose rotations exactly. Diagonal transitions commute and lose the order of the rotations, and delta-rule transitions are exact rotations only where their gates saturate (Figure~\ref{fig:concept} and Section~\ref{sec:problem}). On the sphere, linear-attention models and sliding-window softmax attention drift beyond the training horizon, full-window softmax attention fails abruptly, and a model given the composed rotation stays accurate (Table~\ref{tab:sphere}). In the panoramas the models follow each rotation but lose their absolute pose and fail to redraw revisited views (Table~\ref{tab:pano}).

\section{When Can Linear Attention Compose Rotations?}\label{sec:problem}

\paragraph{Ordered composition.}
Rotations about different axes do not commute. For quarter turns $X$ and $Y$ about two orthogonal axes, $XY\neq YX$. A tracker must therefore keep the order of the increments in~\eqref{eq:task}, not only their sum. Section~\ref{sec:intro} recalled that models of constant depth cannot track $A_5\le\SO$ at every length. Recurrent models can, if their transitions represent the group. Unrolling the recurrence~\eqref{eq:linattn} gives
\begin{equation}\label{eq:unroll}
S_N=A_N\cdots A_1\,S_0+\sum_{k=1}^{N}A_N\cdots A_{k+1}\,B_k .
\end{equation}
Each write $B_k$ enters the state once, and only the later transitions act on it. The writes could store the increments themselves, but the readout would then have to compose all of them at every step, which is the task softmax attention faces. We ask instead whether the transitions can apply each rotation to the content already stored, making the state follow the orientation. Our claims concern this composition by products of transitions, the longest of which is $P_N=A_N\cdots A_1$.

\paragraph{Requirements on a transition.}
The simplest way to compose rotations is to let each transition act as the rotation itself. Let $\rho$ map rotations to matrices with $\rho(RR')=\rho(R)\,\rho(R')$, and set $A_t=\rho(\Delta R_t)^{\top}$. Then
\begin{equation}\label{eq:ideal}
\begin{aligned}
P_N&=\big(\rho(\Delta R_1)\cdots\rho(\Delta R_N)\big)^{\top}\\
&=\rho(\Delta R_1\cdots\Delta R_N)^{\top},
\end{aligned}
\end{equation}
and the state follows the composed rotation exactly at every length. Two properties are needed at once: 1) The transitions must not commute when the rotations do not, to keep the order of the increments, and 2) they must be isometric, to keep the stored content from fading or growing over many steps,
\begin{align}
A_tA_{t'}&\neq A_{t'}A_t\ \ \text{if}\ \ \Delta R_t\Delta R_{t'}\neq\Delta R_{t'}\Delta R_t,\label{eq:noncomm}\\
\|P_Nx\|&=\|x\|\ \ \text{for all } x\in\R^{d_k}.\label{eq:isometric}
\end{align}
A faithful orthogonal representation has both properties. Faithfulness, $\rho(R)\neq\rho(R')$ for $R\neq R'$, gives~\eqref{eq:noncomm}, since $A_tA_{t'}=\rho(\Delta R_{t'}\Delta R_t)^{\top}$ and $A_{t'}A_t=\rho(\Delta R_t\Delta R_{t'})^{\top}$. Orthogonality, $\rho(R)^{\top}\rho(R)=I$, gives~\eqref{eq:isometric}.

\paragraph{Diagonal transitions.}
GLA, Mamba and LRU~\cite{orvieto2023resurrecting} use diagonal transitions $A_t=\mathrm{Diag}(\lambda_t)$, real or complex. Mamba-3~\cite{lahoti2026mamba} uses complex diagonal transitions, which act as rotary embeddings with input-dependent angles, and RoPE~\cite{su2024roformer} corresponds to fixed angles. Diagonal matrices commute. Hence $P_N=A_{\pi(N)}\cdots A_{\pi(1)}$ for every permutation $\pi$ of the steps, and~\eqref{eq:noncomm} fails. A complex eigenvalue $\lambda_{t,j}=r_{t,j}e^{i\theta_{t,j}}$ rotates a plane by $\theta_{t,j}$, and $P_N$ rotates it by the sum $\sum_t\theta_{t,j}$. Diagonal transitions can therefore track rotations about one fixed axis, whose angles add, but they cannot compose rotations about different axes.

\paragraph{Delta-rule transitions.}
DeltaNet and its gated forms use
\begin{equation}\label{eq:delta}
A_t=\big(I-\beta_tk_tk_t^{\top}\big)\,\mathrm{Diag}(\alpha_t),\qquad\|k_t\|=1,
\end{equation}
with $\beta_t=2s(z_t)\in(0,2)$ for the sigmoid $s(z)=1/(1+e^{-z})$ and real gates $|\alpha_{t,i}|\le1$. DeltaNet sets $\alpha_t=1$, Gated DeltaNet uses one gate in $(0,1)$ per step, and KDA~\cite{kimi2025linear} uses one per channel. Complex KDA~\cite{siems2026complexkdaunderstandingenhancing} also allows negative gates, $\alpha_{t,i}=2s(w_{t,i})-1$, with which a single transition can have complex eigenvalues and rotate a plane. These transitions do not commute and can express rotations. However, $I-\beta kk^{\top}$ fixes every direction orthogonal to $k$ and maps $k$ to $(1-\beta)k$. Its singular values are $1$ and $|1-\beta|$. Since $\sigma_{\min}(XY)\le\sigma_{\min}(X)\,\|Y\|$ and $\|\mathrm{Diag}(\alpha_t)\|\le1$,
\begin{equation}\label{eq:gap}
\begin{aligned}
\sigma_{\min}(A_t)&\le|1-\beta_t|<1,\\
|\det P_N|&=\prod_{t=1}^{N}\Big(|1-\beta_t|\prod_i|\alpha_{t,i}|\Big).
\end{aligned}
\end{equation}
A transition is therefore orthogonal only if $\beta_t\in\{0,2\}$ and $|\alpha_{t,i}|=1$, which requires the gate logits to diverge. In that limit $s'(z)=s(z)\,(1-s(z))\to0$, and the gradient through the gates vanishes. At every finite logit, each transition shrinks some direction of the state, and the volume factor $|\det P_N|$ tends to zero unless $\sum_t\big(1-|1-\beta_t|\big)<\infty$, which again requires saturated gates. An orthogonal product would keep $|\det P_N|=1$.

\paragraph{Contraction and drift.}
Transitions that miss an exact rotation fail in one of two regimes. In the first, they contract. Suppose that they are independent and identically distributed and invertible, with finite $\mathbb{E}\log\|A_t\|$ and $\mathbb{E}\log\|A_t^{-1}\|$. Suppose also that the semigroup they generate is strongly irreducible, with no invariant finite union of proper subspaces, and proximal, containing a matrix with a unique eigenvalue of largest modulus. Then the top Lyapunov exponent is simple, and $\sigma_2(P_N)/\sigma_1(P_N)\to0$ exponentially fast almost surely~\cite{furstenberg1960products,guivarch1985frontiere}. The normalized product $P_N/\|P_N\|$ then approaches a matrix of rank one, which keeps a single direction of the stored state and cannot hold an orientation. In the second regime, the transitions are rotations with small errors, $\Delta\hat R_t=\Delta R_t\exp([\varepsilon_t]_\times)$, where $[\varepsilon]_\times$ is the cross-product matrix and the $\varepsilon_t$ are independent and isotropic with $\mathbb{E}[\varepsilon_t\varepsilon_t^{\top}]=\eta^2I$. Let $\hat R_N=R_0\,\Delta\hat R_1\cdots\Delta\hat R_N$. To first order in the $\varepsilon_t$, the accumulated error $R_N^{\top}\hat R_N$ is a rotation by the sum of the $N$ errors, each rotated into the frame of step $N$, and its angle $\vartheta_N$ obeys
\begin{equation}\label{eq:drift}
\mathbb{E}\,\vartheta_N^2\approx3\eta^2N .
\end{equation}
The approximation holds while $3\eta^2N\ll1$. In this regime the error performs a random walk on $\SO$ whose root-mean-square angle grows like $\sqrt N$, until it spreads over the group and its angle approaches the chance level. In both regimes the error grows with the number of rotations. These arguments rule out exact composition at finite gate values, not approximate tracking, whose error over a finite horizon Sections~\ref{sec:sphere} and~\ref{sec:pano} measure.

\paragraph{Softmax attention.}
Softmax attention keeps the past tokens themselves rather than a recurrent state of fixed size. Its cost therefore grows with the length of the video, and long video models restrict it to a sliding window of recent frames. A window of $w$ frames attends only to the last $w$ frames. Older information can reach the model only through the frames it has generated. Full attention over all frames, which we use on our short videos as the most favorable case, keeps every action but must recompose the rotation from all of them at every frame. Unless $\mathrm{TC}^0=\mathrm{NC}^1$, transformers of constant depth cannot do this exactly at every length.

\section{A Sphere Diagnostic}\label{sec:sphere}

\begin{figure}[t]
\centering
\begin{minipage}[t]{0.48\textwidth}
\centering
\includegraphics[width=\linewidth]{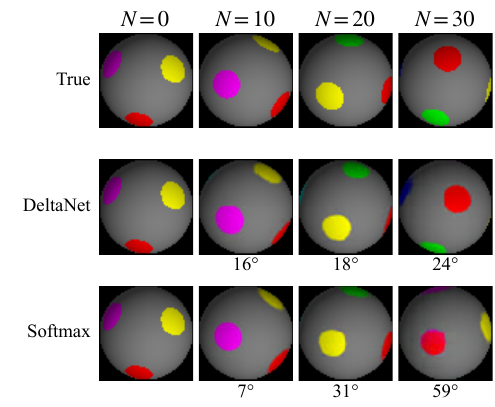}
\caption{One test episode generated frame by frame from the first frame and the rotations, by DeltaNet and by softmax attention over time. The number under a frame is its geodesic error. Training covers $N\le15$ rotations. Figure~\ref{fig:rollouts} shows more mixers.}
\label{fig:strip}
\end{minipage}\hfill
\begin{minipage}[t]{0.48\textwidth}
\centering
\includegraphics[width=\linewidth]{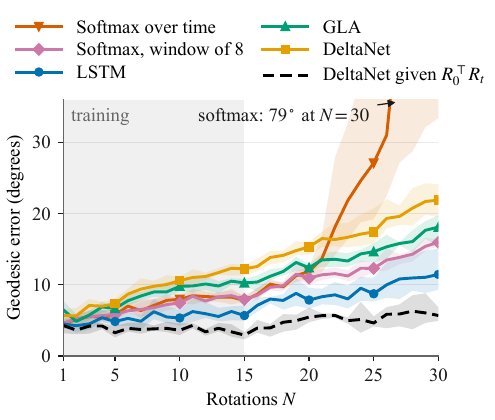}
\caption{Geodesic error of the generated frames against the number of rotations, mean over five seeds with their range shaded. The grey region is the training horizon.}
\label{fig:curves}
\end{minipage}
\end{figure}

\paragraph{Task.}
A sphere carries six dots at $\pm e_1,\pm e_2,\pm e_3$, and antipodal dots have complementary colors, so a single view determines the orientation. An episode draws $R_0$ uniformly from $\SO$ and shows it in the first frame. The sphere is then rotated $N$ times by~\eqref{eq:task} with
\begin{equation}\label{eq:steps}
\Delta R_t=\exp\!\big(\theta\,[u_t]_\times\big),\qquad\theta=1.4\ \mathrm{rad},
\end{equation}
where the axis $u_t$ is uniform on the unit sphere. The model receives the action $a_t=\mathrm{vec}(\Delta R_t)$ with every frame. Frames are rendered at $64\times64$ pixels (Figure~\ref{fig:strip}).

\paragraph{Model.}
All models share one backbone, a pixel-space video transformer with 6 blocks of width 256, spatial attention within each frame and AdaLN conditioning on the action. A temporal mixer is the only layer that connects frames. It scans every patch position and a register token along time and applies one transition per frame, so a failure to track is a failure of the mixer. The backbone is trained as a DiT with diffusion forcing~\cite{chen2024diffusion}, predicting the clean frame under a velocity loss. Its spatial layers are first trained on single frames and then shared by all mixers, and each mixer is trained on episodes with $N\sim\mathrm{U}[1,15]$ rotations in which every frame is visible. Appendix~\ref{app:setup} gives the details.

\paragraph{Evaluation.}
At test time the model sees the first frame only and generates the next 30 frames one at a time from the actions, each with 5 Euler steps from noise while the earlier frames are re-noised to level $0.2$. Its own frames are then the only record of the orientation, so an error in one frame is carried into the next, and $N=30$ is twice the training horizon. A Kabsch fit~\cite{kabsch1976solution} to the dots of each generated frame gives its orientation $\hat R_t$, and we report the geodesic error
\begin{equation}\label{eq:geodesic}
d(\hat R,R)=\arccos\Big(\tfrac12\big(\operatorname{tr}(\hat R^{\top}R)-1\big)\Big),
\end{equation}
for which a uniformly random guess scores $\pi/2+2/\pi\approx126.5^\circ$ on average. Errors are averaged over 64 test episodes.

\begin{table}[t]
\centering
\small
\setlength{\tabcolsep}{3pt}
\begin{tabular}{@{}>{\raggedright\arraybackslash}p{1.55in}ccc@{}}
\toprule
Mixer & $N{=}5$ & $N{=}15$ & $N{=}30$ \\
\midrule
Softmax~\citep{vaswani2017attention} & 5.8 & 7.8 & 79.4$\,\pm\,$38.6 \\
Softmax, window of 8 frames & 5.8 & 7.9 & 16.0$\,\pm\,$0.3 \\
\midrule
LSTM & 4.8 & 5.7 & 11.5$\,\pm\,$2.3 \\
GLA~\citep{yang2024gla} & 6.7 & 10.3 & 18.1$\,\pm\,$1.7 \\
Mamba-3~\citep{lahoti2026mamba} & 6.4 & 9.0 & 21.1$\,\pm\,$1.5 \\
\midrule
DeltaNet~\citep{yang2024parallelizing} & 7.3 & 12.2 & 21.9$\,\pm\,$1.8 \\
Gated DeltaNet & 8.5 & 13.0 & 23.0$\,\pm\,$1.3 \\
Complex KDA$\times2$ & 7.9 & 11.6 & 23.4$\,\pm\,$1.7 \\
\midrule
DeltaNet given $R_0^{\top}R_t$ & 3.3 & 2.9 & 5.7$\,\pm\,$0.7 \\
\bottomrule
\end{tabular}
\caption{Geodesic error in degrees on the sphere, generated frame by frame from the first frame, mean over five seeds, with the standard deviation over seeds at $N=30$. Training covers $N\le15$ rotations, so $N=30$ is twice the training horizon. Chance is $126.5^\circ$. Softmax attention uses RoPE along time, over all frames or over a sliding window of the last 8 frames. The last row receives the composed rotation instead of the increments.}
\label{tab:sphere}
\end{table}

\paragraph{Results.}
Table~\ref{tab:sphere} and Figure~\ref{fig:curves} report the error over five seeds, and Figure~\ref{fig:strip} shows one rollout. Within the training horizon every mixer tracks the sphere, with errors at $N=15$ from $5.7^\circ$ for the LSTM to $13.0^\circ$ for Gated DeltaNet. Beyond it the linear mixers drift. At $N=30$ GLA reaches $18.1^\circ$, Mamba-3 $21.1^\circ$ and the three delta rules $22^\circ$ to $23^\circ$, with or without gates and signed eigenvalues, and their errors grow steadily with $N$, as Section~\ref{sec:problem} predicts. Softmax attention fails abruptly beyond the horizon, reaching $79^\circ$ on average and between $33^\circ$ and $131^\circ$ across seeds. The LSTM drifts least, to $11.5^\circ$, since its nonlinear transition is not bound by the arguments of Section~\ref{sec:problem}, but it trains sequentially. The last row of Table~\ref{tab:sphere} gives DeltaNet the composed rotation $R_0^{\top}R_t$ through AdaLN in place of the increments. It stays at $5.7^\circ$ at $N=30$, against $21.9^\circ$ with the increments, so the failure lies in composing the increments, not in perceiving the sphere.

\begin{figure}[t]
\centering
\includegraphics[width=\textwidth]{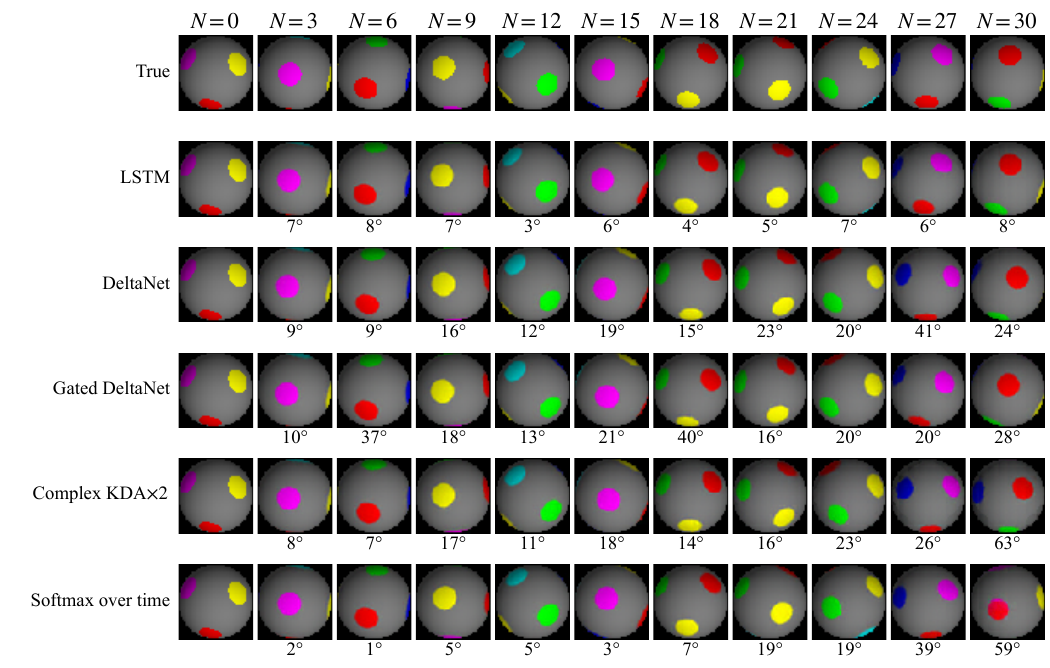}
\caption{The test episode of Figure~\ref{fig:strip}, every third frame, generated by the first seed of five mixers. The number under a frame is its geodesic error.}
\label{fig:rollouts}
\end{figure}

Figure~\ref{fig:rollouts} shows the episode of Figure~\ref{fig:strip} for five mixers. The LSTM stays within $9^\circ$ in every frame shown. The delta rules render sharp dots in the wrong places, with errors of $24^\circ$ to $63^\circ$ at $N=30$. Softmax attention over time stays within $5^\circ$ up to $N=15$ and is $59^\circ$ off at $N=30$.

\section{Rotations in Real Scenes}\label{sec:pano}

\begin{figure}[htbp]
\centering
\includegraphics[width=\textwidth]{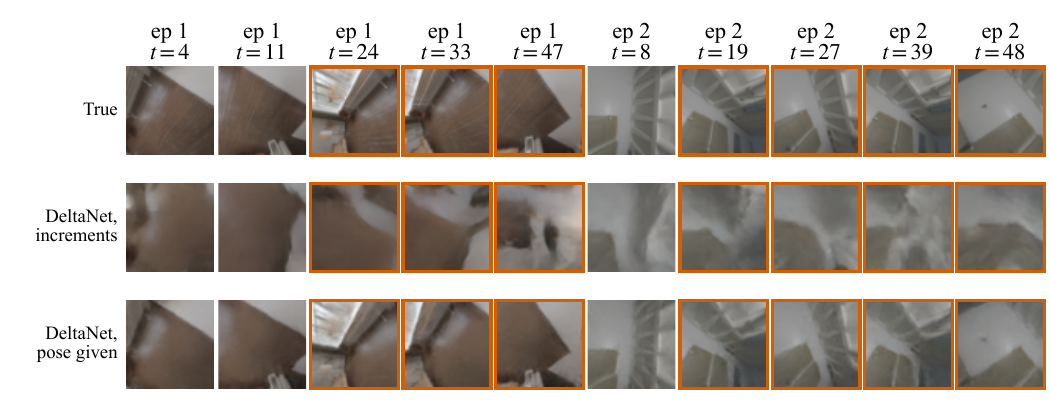}
\caption{Returns in the Panorama World, at generated frames where the camera is back at a context view, in the first two test episodes. Frames beyond the training length are framed in orange. Given the increments, DeltaNet does not know where it is. Given the composed pose, it redraws the view.}
\label{fig:pano-returns}
\end{figure}

\begin{figure}[htbp]
\centering
\includegraphics[width=\textwidth]{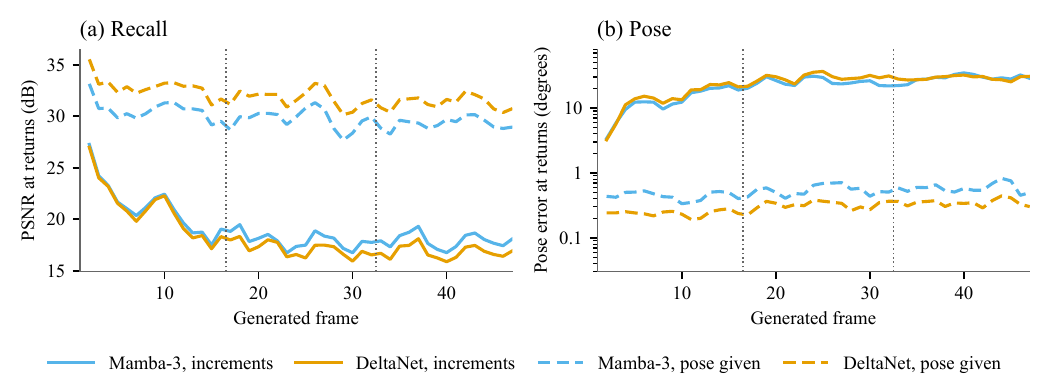}
\caption{Recall at the returns against the generated frame, smoothed over three frames and averaged over the seeds. Dotted lines mark one and two training lengths. (a) PSNR. (b) Median pose error.}
\label{fig:pano-curves}
\end{figure}

In the Panorama World, a camera rotates by $10^\circ$ to $40^\circ$ per frame about random axes inside real $360^\circ$ scenes~\cite{polyhaven}, rendered at $64\times64$ pixels. After 16 context frames it wanders for one to four steps and rotates back to a random context view, on which it lands exactly, so recalling that view requires composing the rotations along a path the context never took. Models train on 32 frames and generate 48 (Appendix~\ref{app:pano}). Table~\ref{tab:pano} compares Mamba-3 and DeltaNet, one mixer from each family of Section~\ref{sec:problem}, given the increments or the composed pose. Given the increments, both follow every rotation to within about $1^\circ$, yet their absolute pose drifts to $26^\circ$ and $31^\circ$ at twice the training length. They also fail to redraw a context view when the camera returns to it, at about 21\,dB already within the training length against 30 to 33\,dB with the pose. Softmax attention over the last 16 frames does no better, with an absolute error of $32^\circ$ and returns at 21\,dB within the training length. The failure therefore lies in composing the rotations, not in following each one. Figures~\ref{fig:pano-returns} and~\ref{fig:pano-curves} show the returns and the recall against the generated frame.

\begin{table}[htbp]
\centering
\small
\setlength{\tabcolsep}{2.5pt}
\begin{tabular}{lcccc}
\toprule
 & \multicolumn{2}{c}{Error ($^\circ$)} & \multicolumn{2}{c}{Return PSNR (dB)} \\
\cmidrule(lr){2-3}\cmidrule(lr){4-5}
Mixer & Step & Absolute & 1--16 & 33--48 \\
\midrule
\multicolumn{5}{l}{\textit{Given the increments $\Delta R_t$}} \\
Mamba-3 & 1.2$\pm$0.1 & 25.8$\pm$1.2 & 20.8$\pm$0.2 & 17.9$\pm$0.3 \\
DeltaNet & 1.2$\pm$0.1 & 30.8$\pm$3.4 & 20.5$\pm$0.1 & 16.7$\pm$0.5 \\
Softmax, $w{=}16$ & 1.3$\pm$0.1 & 31.8$\pm$3.5 & 20.6$\pm$0.2 & 17.0$\pm$0.7 \\
\midrule
\multicolumn{5}{l}{\textit{Given the composed pose $R_0^{\top}R_t$}} \\
Mamba-3 & 2.1$\pm$0.6 & 1.7$\pm$0.6 & 30.4$\pm$0.8 & 29.2$\pm$1.0 \\
DeltaNet & 1.5$\pm$0.2 & 1.2$\pm$0.1 & 32.6$\pm$0.7 & 31.2$\pm$0.7 \\
\bottomrule
\end{tabular}
\caption{Panorama World, mean and standard deviation over five seeds. Errors are medians over generated frames 17 to 32, and return PSNR is taken over generated frames 1--16 and 33--48.}
\label{tab:pano}
\end{table}

\section{Limits and Outlook}\label{sec:related}

The models receive the exact rotation of every step, while practical world models must learn the effects of their actions from data. We track orientation only. Camera control and end-effector tracking need full poses in $\mathrm{SE}(3)$, and an affine state update through the write $B_t$ in~\eqref{eq:linattn} may extend our analysis to translation. We leave this extension, and the design of transitions that compose rotations exactly while keeping parallel training, to future work.

\bibliographystyle{plainnat}
\bibliography{References/references}
\appendix
\section{Sphere Setup}\label{app:setup}

\paragraph{Backbone.}
Frames are rendered at $64\times64$ and split into $8\times8$ patches, giving 64 patch tokens and one register token per frame. The backbone has 6 blocks of width 256. Each block applies the temporal mixer across frames with 4 heads of dimension 32, spatial attention within a frame with 4 heads and an MLP, with AdaLN conditioning on embeddings of the action and of the noise level. The model has about 9.5M parameters. Training uses AdamW at learning rate $2\times10^{-4}$, weight decay $0.01$, batch size 8, gradient clipping at 1 and full precision.

\paragraph{Training.}
Every frame $x$ receives its own noise level $\tau$, drawn as $\sigma(0.8+0.8z)$ with $z\sim\mathcal N(0,1)$, and the network predicts the clean frame $\hat x$ from $x_\tau=(1-\tau)\,x+\tau\,\epsilon$ with $\epsilon\sim\mathcal N(0,I)$. The loss is the squared error of the implied velocity $(x_\tau-\hat x)/\max(\tau,0.05)$ against $\epsilon-x$~\cite{li2025back}. The first frame is held clean and left out of the loss, and we keep an exponential moving average of the weights with decay $0.999$ for evaluation. The spatial layers, embeddings and AdaLN layers come from a model trained for 40k steps on single frames with the same loss and batch size 32. Each temporal mixer starts fresh with the output gate of its AdaLN sublayer at zero, so training starts from the image model. We fine-tune for 30k steps on episodes with $N\sim\mathrm{U}[1,15]$ rotations, after 3k steps with $N=3$.

\paragraph{Sampling and scoring.}
At test time the first frame is given and every later frame is generated in turn. Frame $t$ starts from noise and takes 5 Euler steps of the implied velocity, while frames $1,\dots,t-1$ are re-noised once to level $0.2$ and frame 0 stays clean. The model sees frames $0,\dots,t$ only, which is exact for causal mixers. These two numbers were fixed before the evaluation, on 64 held-out episodes and the first seed of six earlier models, as the setting with the lowest mean error over $N=5,\dots,30$ among those that keep the generated frames sharp. Each test episode is one rollout of 30 rotations. The pixels of a generated frame are assigned to dots by color, and the mean surface normal of each dot is aligned with its axis by a Kabsch fit~\cite{kabsch1976solution}. A frame with fewer than two recognized dots counts as a chance-level error. Errors are averaged over 64 test episodes.

\paragraph{Pose-given control.}
The pose-given DeltaNet receives $\mathrm{vec}(R_0^{\top}R_t)$ in place of the increments, through the same linear embedding, and is otherwise identical to DeltaNet.

\section{Panorama World}\label{app:pano}

Panoramas are the 1K high dynamic range images of Poly Haven~\cite{polyhaven}, tone mapped and resized to $512\times256$. Leaving out panoramas of sky only leaves 938, of which 113 are held out for testing. Views have a field of view of $90^\circ$. At every frame the camera rotates about a uniformly random axis of its own frame. A loop episode wanders for 1 to 4 steps, then returns to a random context view along the geodesic, in equal steps of at most $40^\circ$, and lands on it exactly. Three quarters of the training episodes are loops. All frames share the time embedding of frame 0.

The backbone has 8 blocks of width 384, with 6 temporal heads of dimension 64 and 6 spatial heads, about 30M parameters. It is pretrained on single views for 20k steps at batch size 64 and trained with each mixer for 30k steps at batch size 8, with the loss and noise schedule of the sphere and the 16 context frames held clean. The action is $\mathrm{vec}(\Delta R_t)$, or $\mathrm{vec}(R_0^{\top}R_t)$ when the pose is given. The evaluation uses 32 held-out loop episodes and the sampler of the sphere.

The absolute error of a generated frame is $\|\omega\|$ for the $\omega$ that minimizes the squared error between the frame and the panorama rendered at $R_t\exp([\omega]_\times)$, found by Adam from 9 starts. It is computed on frames that the context has seen at least a quarter of, on the seen pixels only. The step error registers frame $t$ to frame $t-1$ by warping, without starting from the commanded increment, and compares the fit with $\Delta R_t$. On the true frames the median errors are $0.03^\circ$ and $0.06^\circ$.

\end{document}